\documentclass[10pt,twocolumn,letterpaper]{article}

\usepackage[pagenumbers]{cvpr}

\usepackage{cuted}
\usepackage{currfile}
\usepackage{caption}
\usepackage{subcaption}
\usepackage{multirow}
\usepackage{xspace}
\usepackage{bm}
\usepackage{enumitem}
\usepackage[table,dvipsnames]{xcolor}
\usepackage{tabularx}
\newcolumntype{Y}{>{\centering\arraybackslash}X}
\setlist{nosep,leftmargin=*}
\usepackage{wrapfig}
\usepackage{graphicx}
\usepackage{booktabs}
\usepackage{tabularray}
\usepackage[innercaption]{sidecap}
\usepackage{colortbl}
\usepackage[accsupp]{axessibility}
\usepackage{float}
\usepackage{makecell}
\usepackage{stfloats}
\IfFileExists{soul.sty}{\usepackage{soul}\sethlcolor{cyan!15}}{}
\usepackage{xcolor}
\usepackage{arydshln}
\newcommand{\ours}{\cellcolor{MidnightBlue!8}}
\newcommand{\tablestyle}[1]{\setlength{\tabcolsep}{#1}\renewcommand{\arraystretch}{1.1}\centering\footnotesize}
\newcommand{\mref}[1]{\textcolor{cvprblue}{#1}}

\newcommand{\method}{Stroke-JEPA\xspace}

\newcommand{\stroke}[1]{S_{#1}}
\newcommand{\tok}[1]{\bm{e}_{#1}}
\newcommand{\ctx}[1]{\bm{h}_{#1}}
\newcommand{\tgt}[1]{\bm{s}_{#1}}
\newcommand{\pred}[1]{\hat{\bm{s}}_{#1}}
\newcommand{\query}[1]{\bm{q}_{#1}}
\newcommand{\pen}[1]{\bm{p}_{#1}}
\newcommand{\partt}[1]{\bm{P}_{#1}}
\newcommand{\partp}[1]{\hat{\bm{P}}_{#1}}
\newcommand{\gist}[1]{\bm{g}_{#1}}
\newcommand{\gistp}[1]{\hat{\bm{g}}_{#1}}
\newcommand{\plan}[1]{\bm{c}_{#1}}
\newcommand{\fs}{f_{s}}
\newcommand{\fctx}{f_{\phi}}
\newcommand{\ftgt}{f_{\bar\phi}}
\newcommand{\gfine}{g_{\theta}}
\newcommand{\ggist}{g_{\psi}}
\newcommand{\Lpred}{\mathcal{L}_{\mathrm{pred}}}
\newcommand{\Lgist}{\mathcal{L}_{\mathrm{gist}}}
\newcommand{\Lvar}{\mathcal{L}_{\mathrm{var}}}
\newcommand{\LN}{\mathrm{LN}}
\newcommand{\Emb}{\mathrm{Emb}}

\DeclareMathOperator{\SG}{sg}

\definecolor{cvprblue}{rgb}{0.21,0.49,0.74}
\usepackage[pagebackref,breaklinks,colorlinks,allcolors=cvprblue]{hyperref}

\def\confName{CVPR}
\def\confYear{2027}

\title{\vspace{-12.5mm}Stroke-JEPA: Sketching the World One Stroke at a Time\vspace{-6mm}}

\author{
\textbf{\href{https://chaitron.github.io}{Chaitat Utintu}}$^{1,2}$, \hspace{.3cm}
\textbf{\href{https://thecoder1012.github.io}{Arkaprabha Basu}}$^{1,3}$, \hspace{.3cm}
\textbf{\href{https://www.surrey.ac.uk/people/yi-zhe-song}{Yi-Zhe Song}}$^{1}$\\
$^{1}$ SketchX, Surrey Institute for People-Centred Artificial Intelligence (PAI), University of Surrey\\
$^{2}$ UKRI AI: CDT in AI for Digital Media Inclusion \hspace{.4cm} $^{3}$ CoSTAR National Lab\\
{\texttt{\{chaitat.u, a.basu, y.song\}@surrey.ac.uk}}
}

\begin{document}
\twocolumn[{%
\renewcommand\twocolumn[1][]{#1}%
\maketitle
    \captionsetup{type=figure}
    \vspace{-0.8cm}
     \includegraphics[width=\linewidth]{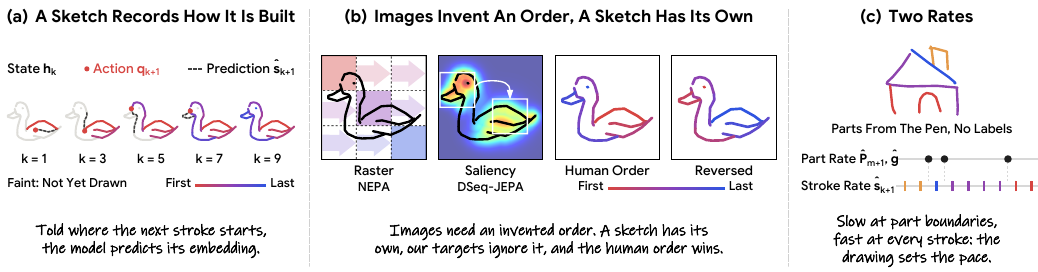} \\[-0.8cm]
    \caption{\textbf{A sketch records the building of a world.}
(a)~The page after $k$ strokes is a state $\ctx{k}$, the pen-down point of the
next stroke an action $\query{k+1}$, and \method must predict the embedding
$\pred{k+1}$ of what that stroke will be: a sketch is the recorded rollout of
a human predictive process (colour: drawing order). (b)~Sequential image JEPAs
must invent an order, raster (NEPA) or saliency (DSeq-JEPA, illustrative), and
in DSeq-JEPA the saliency also selects the targets. A sketch has its author's order,
and in \method the targets are the same under any permutation (reversed: same
strokes, same targets), so order can be varied alone. (c)~Two rates: a coarse
predictor runs at part boundaries found from pen jumps and a fine one at every
stroke, a hierarchy whose slow timescale the drawing sets, with no part labels. The coarse predictor forecasts the next part and the gist of the rest.}
    \label{fig:teaser}
    \vspace{0.5em}
}]

\begin{abstract}
\par\vspace{-1.4em}
A photograph records how the world looks. A sketch records how a person \emph{builds} a picture of it, one stroke at a time, deciding at every moment what to draw next. Every sketch is thus the recorded rollout of a human predictive process, with the state, the actions and the hierarchy on the page. Sequential and hierarchical JEPAs assume this structure, and images lack it: a sequential JEPA on images must invent an order, and a saliency order also picks the targets. \method is a JEPA trained on this record. A causal context encoder reads strokes in drawing order, and a predictor, told only where the next stroke starts, regresses the full-attention target encoder's embedding of it. Without sequence-position embeddings, permuting a sketch changes the prediction trajectory but no target, so drawing order can be ablated alone: the human order is prominent among five. On Sketchy, a coarse predictor at part boundaries found from pen jumps forecasts the next part and the gist of the rest: a hierarchy whose slow timescale the drawing sets, with no part labels. Pre-trained on QuickDraw, \method transfers to TU-Berlin and Sketchy better than raster JEPAs trained on the same sketches, with a third of their parameters and under a sixth of their compute on an average sketch, and it leads where the record matters: it recognises unfinished sketches earlier, spots a foreign stroke, matches strokes across views without training (96\% \vs 79\% Recall@1) and picks a sketch's missing stroke by prediction error (17\% \vs 6\% Top-1).
\end{abstract}

\section{Introduction}
\label{sec:intro}
\vspace{0.5mm}

There are two kinds of visual record of the world. A photograph records how
it looks. A freehand sketch records how a person \emph{builds} a picture of
it: which stroke came first, where the pen went next, and when one part was
finished and the next begun. People draw with regularity, the defining parts
before the detail, and at two rates, strokes following one another quickly
while the choice of what to draw next changes
slowly~\cite{vansommers1984drawing,fan2023drawing,eitz2012humans,muhammad2018abstraction}.
Every sketch is thus the recorded rollout of a human predictive process, with
the state, the actions and the hierarchy on the page (\cref{fig:teaser}a).

That process is what latent world models claim intelligence is made of.
Joint-Embedding Predictive Architectures (JEPAs)~\cite{lecun2022path,assran2023ijepa}
predict the representation of what is not yet seen from what is, and recent
members of the family have turned to \emph{sequential} prediction: NEPA~\cite{xu2025nepa} predicts the next patch
embedding in raster order, DSeq-JEPA~\cite{he2026dseqjepa} the next salient
region, seq-JEPA~\cite{ghaemi2025seqjepa} the next glimpse, LeWorldModel~\cite{maes2026lewm} the next frame given an action, and
hierarchical JEPAs (H-JEPA~\cite{lecun2022path}) stack a slow predictor over a
fast one, so far realised
mainly
for navigation and
manipulation~\cite{zhang2026hierarchical,zhang2026hjepa}.
Images have no order, so one must be invented, and in DSeq-JEPA the saliency
that sets it also chooses the targets (\cref{fig:teaser}b). The timescale of a
hierarchy is a horizon chosen by hand, such as a fixed stride per level~\cite{zhang2026hjepa}.
A sketch supplies, in one record, the order, the actions
and the hierarchy that these models assume, so it is where all three can be checked.

The idea is not new in spirit. Neural sketch models from SketchRNN~\cite{ha2018sketchrnn} through Transformers over point sequences~\cite{ribeiro2020sketchformer,lin2020sketchbert} to autoregressive token models~\cite{tiwari2024sketchgpt} all predict or reconstruct the \emph{input}, typically as a Gaussian mixture over $(\Delta x, \Delta y)$ and pen states.
 JEPA's defining move is to make the target an \emph{embedding}, so the predictor must anticipate the role of the next stroke rather than its exact trajectory.

We build that JEPA and call it \method (\cref{fig:teaser}). A \emph{causal} context encoder reads strokes in drawing order, so its output after $k$ strokes is the state of the page, while an EMA target encoder attends over the whole sketch and produces full-sketch-contextualised stroke embeddings. A stroke predictor, given the context so far and a \emph{pen-down query} for where the next stroke starts (the action: \emph{where} is given, \emph{what} must be predicted), regresses that stroke's target. Since neither encoder sees a sequence index, the targets are \emph{trajectory-decoupled}: permuting a sketch changes the path of prediction but not a single target, which turns drawing order into a variable we can ablate with everything else fixed. On top of this, \emph{hierarchical latent dynamics} add a coarse predictor that runs once per part and forecasts the next part and the gist of the remainder, with boundaries from the pen rather than from part labels.

We evaluate the frozen encoder in two regimes. On complete sketches, \method pre-trained on QuickDraw is the strongest of the encoders we pre-train on the same data in every column of \cref{tab:recognition}, with 28M parameters against 86M and 6.7$\times$ fewer operations on an average sketch. It also leads where the vector record matters (\cref{sec:downstream}): \method recognises a sketch from its first quarter of physical strokes better than raster JEPAs (29.5\% \vs 26.5\% Top-1), flags a foreign stroke from another sketch of the same class (AP 71.4 \vs 66.2), re-identifies strokes across affine views (96.1\% \vs 78.7\% Recall@1) and picks a sketch's missing stroke among 16 candidates from its prediction error (16.9\% \vs 6.1\% Top-1).
Ablations with order-free targets favour the human drawing order. On Sketchy, whose sketches have over three times as many physical strokes, the hierarchy improves the encoder further on all three datasets, by 1.3 to 3.0 Top-1 points.

\noindent\textbf{Contributions:}\par\nopagebreak
\begin{itemize}[beginpenalty=10000]
\item \method, to our knowledge the first JEPA for vector sketches, which treats a drawing as the recorded rollout of a predictive process: next-stroke latent prediction in human drawing order with a pen-down query, and trajectory-decoupled targets that make drawing order a controllable variable, with everything else fixed.
\item Hierarchical latent dynamics, a coarse predictor that runs at part boundaries and forecasts the next part and the remaining gist, shaping the encoder at the timescale of parts without any part labels: an H-JEPA-style hierarchy~\cite{lecun2022path} whose slow timescale comes from the data.
\item A stroke-level evaluation (recognition from sparse prefixes, foreign-stroke detection, cross-view correspondence and stroke repair by prediction error) on which \method outperforms raster JEPAs three times its size, and part correspondence across sketch datasets with its frozen features and no training.
\end{itemize}

\section{Related Work}
\label{sec:related}

\noindent\textbf{Joint-Embedding Predictive Architectures:}
An image can be understood without reproducing every pixel. Self-supervision moved from contrast~\cite{he2020moco,chen2020simclr,caron2020swav,chen2021mocov3} and invariance~\cite{grill2020byol,chen2021simsiam,caron2021dino,zbontar2021barlow,bardes2022vicreg,simeoni2025dinov3} to masking~\cite{bao2022beit,peng2022beitv2,he2022mae,xie2022simmim,wei2022maskfeat,baevski2022data2vec,zhou2022ibot,assran2022msn,oquab2024dinov2}. JEPAs~\cite{lecun2022path} take this further by predicting embeddings: I-JEPA~\cite{assran2023ijepa} uses EMA targets, while V-JEPA~\cite{bardes2024vjepa,assran2025vjepa2} extends this to video. Later work explores motion~\cite{bardes2023mcjepa,zhou2025dinowm,baldassarre2025dinoworld}, targets~\cite{mo2024dmtjepa}, and regularisation~\cite{mo2024cjepa,balestriero2025lejepa,maes2026lewm}. H-JEPA~\cite{lecun2022path,zhang2026hierarchical,zhang2026hjepa} links timescales, letting a slow predictor guide a faster one. Drawing already oﬀers such a setting, since strokes group into parts and parts into objects. Stroke-JEPA builds on this structure, but one question remains: what should be predicted first?

\noindent\textbf{Sequential Self-Supervision \& the Order Problem:}
Predictive coding~\cite{oord2018cpc} and autoregression~\cite{parmar2018imagetransformer,fini2025aimv2,ren2024digpt,chen2020igpt,hua2023randsac} led to semantic targets and alternative orders~\cite{elnouby2024aim,chang2022maskgit,li2024mar,tian2024var,yu2025rar}. More recently, NEPA~\cite{xu2025nepa} uses raster order, seq-JEPA~\cite{ghaemi2025seqjepa} uses actions, and DSeq-JEPA~\cite{he2026dseqjepa} predicts salient regions sequentially. However, these methods must construct an order for images, and DSeq-JEPA also changes \emph{which} regions become targets. Sketches instead record the decisions of a human drawer~\cite{qiu2023drawingorder}. On sketches, CoSE~\cite{aksan2020cose} predicts where the next stroke starts and then its embedding, but its targets are autoencoder codes, its strokes are not in drawing order, and it serves diagram completion. Although drawing orders vary, the strokes remain fixed, letting us isolate what order contributes.

\noindent\textbf{Sketch Representation Learning:}
Order and parts matter for sketches, where a few strokes can already convey an object~\cite{eitz2012humans,yu2017sketchanet,alaniz2022primitives,qu2023sketchxai}. Drawing unfolds through planned parts~\cite{vansommers1984drawing,fan2023drawing}, while event boundaries relate to prediction error~\cite{zacks2007event,kurby2008segmentation}, motivating our coarse targets and repair (\cref{sec:downstream}). Sketch datasets and partial retrieval~\cite{sangkloy2016sketchy,zou2018sketchyscene,bhunia2020sketchless} expose this progression as the drawing gradually develops. SketchRNN~\cite{ha2018sketchrnn} predicts points, while Transformers~\cite{ribeiro2020sketchformer,lin2020sketchbert,tiwari2024sketchgpt,xu2026sketchformerpp} encode sequences. This opened the way to studying sketches through pretexts~\cite{xu2020deepselfsup,bhunia2021vectorization}, curves~\cite{das2020beziersketch,das2021cloud2curve}, abstraction~\cite{muhammad2018abstraction}, and stroke representations~\cite{das2022sketchode,das2023chirodiff,wang2023sketchknitter,bandyopadhyay2024sketchinr,wang2025vqsgen,zhou2026strokefusion,bhunia2022doodleformer,jain2023vectorfusion,xing2023diffsketcher}. Meanwhile, grouping~\cite{zang2023linking,wang2024sketchgloc,li2018spg,yang2021sketchgnn,zheng2023sketchsegformer,wang2024contextseg} and agents~\cite{vinker2025sketchagent,du2026agentsketch,ren2026videosketcher} exploit stroke structure. However, these methods focus on representing, grouping or generating strokes. We ask a different question: can a partial sketch anticipate what its next stroke, and then its next part, will mean?

\section{Method}
\label{sec:method}

\begin{figure*}[t]
\centering
\includegraphics[width=\textwidth]{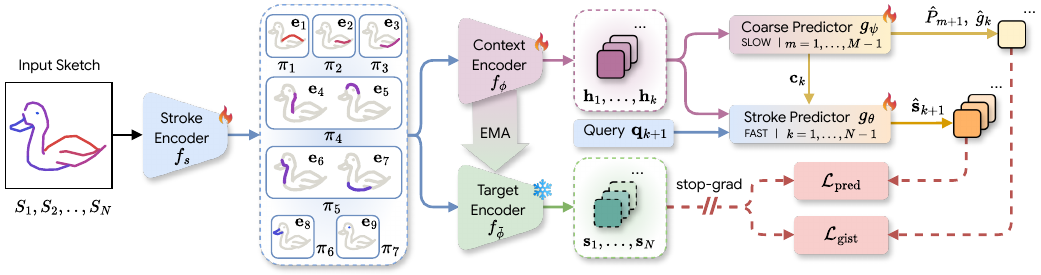}
\caption{\textbf{Overview of \method.} The stroke encoder $\fs$ turns each
stroke into a token $\tok{k}$, and tokens are grouped into parts $\pi_m$ (here,
physical strokes). The causal context encoder $\fctx$ reads the tokens in
drawing order, while its EMA copy $\ftgt$ attends over the whole sketch, so the
targets $\tgt{1:N}$ do not depend on that order. At part rate the coarse
predictor $\ggist$ forecasts the next part $\partp{m+1}$ and the gist
$\gistp{b_m}$, forming a plan $\plan{k}$, and then at stroke rate the stroke predictor
$\gfine$ combines $\plan{k}$ with the pen-down query $\query{k+1}$ to predict
$\pred{k+1}$. All targets, computed by the EMA copy $\ftgt$, are under stop-gradient, and the predictors are discarded after pre-training.}
\label{fig:arch}
\end{figure*}

\subsection{Problem Setup and Stroke Tokenisation}
\label{sec:setup}
Given unlabelled vector sketches, we pre-train an encoder by predicting, in
latent space, each next stroke in drawing order. A vector
sketch is a sequence of pen-down-to-pen-up movements, or \emph{physical
strokes}, in drawing order. As one movement often traces several primitives,
we cut it at sharp turns (turning angle ${\geq}75^\circ$, strongest first,
skipping cuts that would leave a piece under 32\,px) and split any
piece longer than 192\,px into equal parts. Segments inherit the chronology
of their parent, so the human order is kept. We call
each segment a \emph{stroke} and write a sketch as
$\mathcal{S}=(\stroke{1},\dots,\stroke{N})$
. A QuickDraw sketch averages 10.0 strokes (5.0 physical).

Each stroke is resampled by arc length to $L{=}32$ points, expressed relative
to its pen-down point $\pen{k}\in[0,1]^2$. A 4-layer Transformer stroke
encoder $\fs$ reads the points through a class token, and the input token is
\begin{equation}
\tok{k}=\LN\big(\fs(\stroke{k})+\Emb(\pen{k})\big)\in\mathbb{R}^{D},
\label{eq:token}
\end{equation}
where $\Emb$ quantises $\pen{k}$ to a $32{\times}32$ grid and sums learned
embeddings of its two coordinates. The token encodes \emph{what} a stroke is
and \emph{where} it starts, but not \emph{when}: \method uses no
sequence-position embedding, so order enters only through the attention masks
of \cref{sec:encoders}.

\noindent\textbf{Pen-Defined Parts:}
Consecutive strokes are grouped into parts $\pi_1,\dots,\pi_M$, which split
$\{1,\dots,N\}$ into contiguous runs, and we write $b_m=\max\pi_m$ for the last
stroke of part $m$. Parts need no annotation, since they come from the pen. On QuickDraw, whose sketches
average 5.0 physical strokes, a part can be one physical stroke, but our QuickDraw models use the
stroke predictor alone (\cref{tab:recognition}, \cref{sec:ablation}). On Sketchy, whose sketches have about 18 physical strokes, a part is a
run of physical strokes that ends when the pen jumps by more than
$\tau{=}0.25$ of the bounding-box diagonal, giving 5.3 parts per sketch. A part
is a unit of drawing rather than a semantic label, although the two can
coincide, as in the house of \cref{fig:hld}.

\subsection{Context and Target Encoders}
\label{sec:encoders}
\method keeps the context/target asymmetry of I-JEPA~\cite{assran2023ijepa}
but realises it with attention masks rather than spatial masking. The
\emph{context encoder} $\fctx$, a 12-layer Transformer of width $D{=}384$ with
a learned start token, is causal: its output at stroke $k$ attends only to
the start token and strokes $1,\dots,k$, so each stroke is seen in the light of
those drawn before it. The \emph{target encoder} $\ftgt$ shares the
architecture, with its own copy of $\fs$ and $\Emb$, but attends over the whole
sketch in both directions:
\begin{equation}
\ctx{k}=\fctx(\tok{1:k}),\qquad
\tgt{1:N}=\LN\big(\ftgt(\bar{\bm{e}}_{1:N})\big),
\label{eq:encoders}
\end{equation}
where $k=0,\dots,N$ and $\ctx{0}$, the output at the start token, describes the
empty canvas. Each $\tgt{k}$ thus encodes the role of stroke $k$ in the finished
drawing as well as its shape.
The weights $\bar{\phi}$, an EMA of $\phi$, receive no gradient. Trained causally and applied unmasked, they let every stroke see the whole sketch, as the last stroke does. $\Lvar$ (\cref{sec:objective}) trains $\phi$ under full attention.

\begin{figure}[H]
\centering
\includegraphics[width=\linewidth]{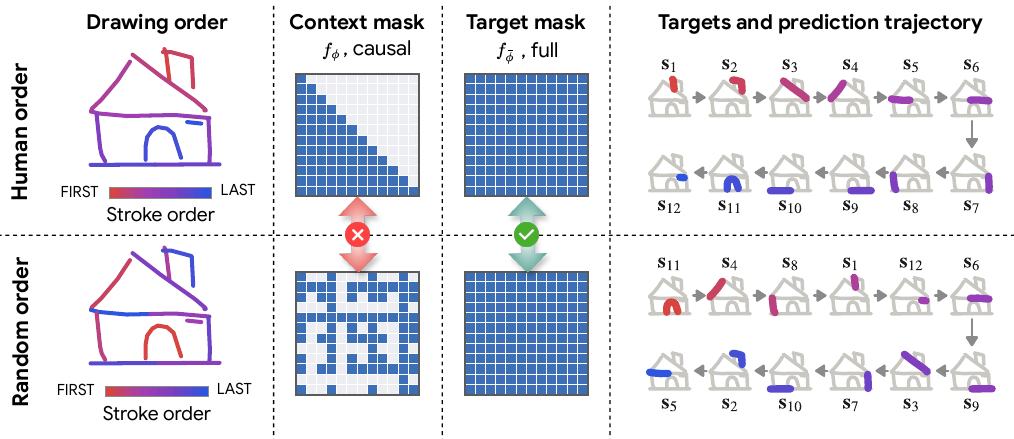}
\caption{\textbf{Trajectory-decoupled targets.} Permuting the strokes (bottom)
changes the causal mask of the context encoder, drawn here in the original
stroke indices, and hence the order in which targets are predicted. The
full-attention target encoder is unaffected and every stroke keeps its target.}
\label{fig:decouple}
\end{figure}

\noindent\textbf{Trajectory-Decoupled Targets:}
No token carries its sequence index and $\ftgt$ uses full attention, so the
target encoder is permutation-equivariant: reordering the strokes reorders the
targets but leaves the target of every stroke unchanged
(\cref{fig:decouple}). Order enters only through the causal mask of $\fctx$
and the sequence of prediction steps. Changing it alters the
\emph{trajectory} along which targets are predicted, never the targets
themselves, which differ only by floating-point rounding, at most
$2.1{\times}10^{-5}$ over 500 QuickDraw
validation sketches under five random permutations each.
This lets us vary order under an order-free target function (\cref{sec:ablation}).
Each pen-down query moves with its stroke.

\subsection{Next-Stroke Prediction with a Pen-Down Query}
\label{sec:fine}
The stroke predictor $\gfine$, a 6-layer causal Transformer, estimates
the target of stroke $k{+}1$ from the context so far and a \emph{pen-down
query} $\query{k+1}=\Emb_q(\pen{k+1})$, a separate spatial embedding of where
the next stroke begins:
\begin{equation}
\begin{gathered}
\pred{k+1}=\gfine(\bm{u}_0,\dots,\bm{u}_k),\quad k=0,\dots,N{-}1,\\
\bm{u}_i=\LN\big(W\big[\LN(\ctx{i});\LN(\query{i+1});\LN(\plan{i})\big]\big),
\end{gathered}
\label{eq:fine}
\end{equation}
where $W$ is a linear map, $[\cdot;\cdot]$ denotes concatenation and
$\plan{i}$ is the plan of \cref{sec:hld}, omitted in \method (fine
only), which uses the stroke predictor alone. Each $\bm{u}_i$ thus combines
what has been drawn with where the next stroke starts. The query plays the role of
DSeq-JEPA's positional token for the next region~\cite{he2026dseqjepa}:
\emph{where} is given, \emph{what} must be predicted. All $N$ steps are trained
in one teacher-forced pass, with $\ctx{0}$ predicting the first
stroke, so every stroke is a target. Compared
with flat prediction of masked strokes, \cref{eq:fine} imposes the drawn order
on the dependencies.

\subsection{Hierarchical Latent Dynamics}
\label{sec:hld}
\begin{figure}[H]
\centering
\includegraphics[width=.96\linewidth]{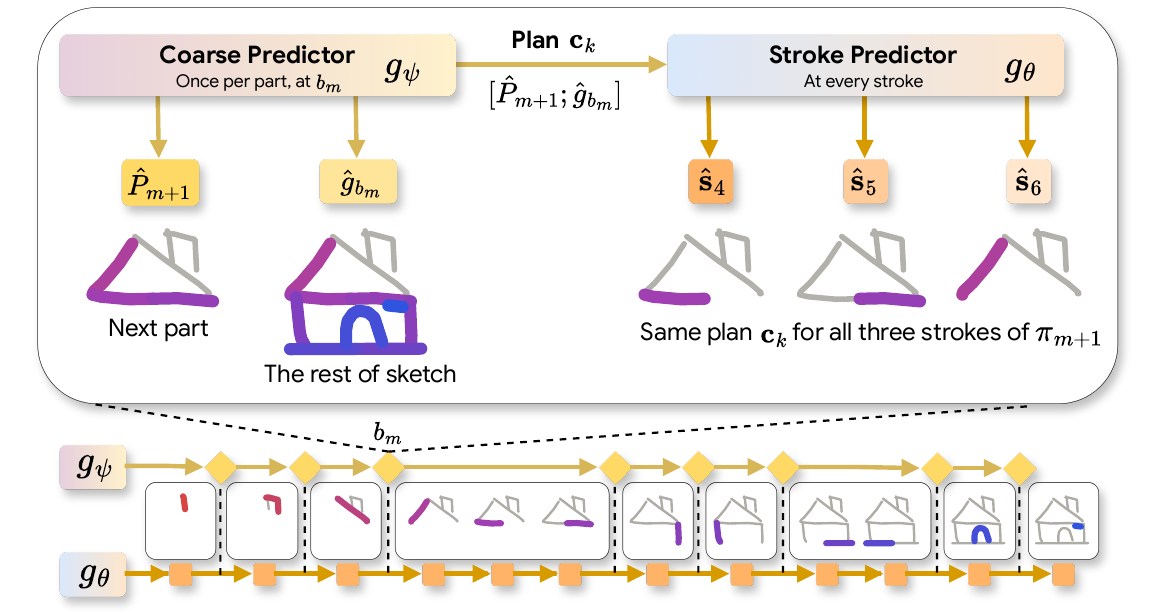}
\vspace{-2mm}
\caption{\textbf{Hierarchical latent dynamics.} The stroke predictor runs at every
stroke. The coarse predictor runs only at part boundaries $b_m$, reading the
context there, and forecasts the mean target of the next part
$\partt{m+1}$ and of the remaining strokes $\gist{b_m}$. Its plan is held for
every stroke of the next part.}
\label{fig:hld}
\end{figure}

Drawing is organised at two rates: strokes follow one another quickly, while
the decision of which part to draw next changes only between parts. \method
mirrors this with latent dynamics at two rates, adding a coarse predictor that
looks one part ahead (\cref{fig:hld}). At
the end of every part but the last, the \emph{coarse predictor} $\ggist$, a
4-layer causal Transformer that reads the context only at part boundaries,
forecasts the next part and the gist of everything not yet drawn,
\begin{equation}
\big(\partp{m+1},\,\gistp{b_m}\big)=\ggist\big(\ctx{b_1},\dots,\ctx{b_m}\big),
\label{eq:coarse}
\end{equation}
regressed onto the mean targets
$\partt{m+1}=\operatorname{mean}_{j\in\pi_{m+1}}\tgt{j}$ and
$\gist{k}=\operatorname{mean}_{j>k}\tgt{j}$.
The part target changes only once per part, and the gist target starts close to
the sketch-level representation and narrows towards the final part as the drawing
proceeds. On Sketchy, the targets are first averaged within each physical stroke
(Supp.).

The two forecasts form a plan $\plan{k}=[\partp{m+1};\gistp{b_m}]$, held for
every stroke of the next part ($b_m\le k<b_{m+1}$), while the strokes of the
first part receive a learned null plan $\plan{\varnothing}$. The plan enters
\cref{eq:fine} without a stop-gradient, so the stroke loss also trains
$\ggist$. The coarse targets require every boundary state $\ctx{b_m}$ to
encode what remains to be drawn at the timescale of parts, which the
next-stroke loss demands only implicitly,
and our ablation finds all of the gain in this pressure on the encoder (\cref{sec:ablation}). The plan is thus optional (\cref{tab:abl_hld}). The result is a two-level hierarchy whose coarse
timescale is set by the data, with no part labels.

\subsection{Training Objective}
\label{sec:objective}
Let $\ell(\bm{a},\bm{b})=\frac{1}{D}\sum_{j=1}^{D}\rho(a_j-b_j)$, with $\rho$
the smooth-$\ell_1$ (Huber) loss with $\delta{=}1$ as in
DSeq-JEPA~\cite{he2026dseqjepa}. With targets under stop-gradient, the stroke
and coarse losses are
\begin{align}
\Lpred &= \big\langle \ell\big(\pred{k},\SG(\tgt{k})\big)\big\rangle_{k},\\
\Lgist &= \big\langle \ell\big(\partp{m+1},\SG(\partt{m+1})\big) \nonumber\\
&\qquad + \ell\big(\gistp{b_m},\SG(\gist{b_m})\big)\big\rangle_{m},
\end{align}
where $\langle\cdot\rangle_k$ averages over all strokes and
$\langle\cdot\rangle_m$ over all part boundaries in a batch.
Besides the EMA target, collapse is prevented by a variance floor
$\Lvar=\frac{1}{D}\sum_{j}\max(0,\gamma-\sigma_j)$ with $\gamma{=}0.5$, the
variance term of VICReg~\cite{bardes2022vicreg}.
Here $\sigma_j$ is the standard deviation of feature $j$ over the strokes of a
batch, computed on an extra full-attention pass of the \emph{online} encoder,
the function that the EMA copies into $\ftgt$, so the floor acts on the encoder
that produces the targets. The objective is
$\mathcal{L}=\Lpred+\lambda_g\Lgist+\lambda_v\Lvar$ with $\lambda_g{=}0.5$
and $\lambda_v{=}0.1$. \method (fine only) sets $\lambda_g{=}0$.

\begin{figure*}[t]
\centering
\includegraphics[width=\textwidth]{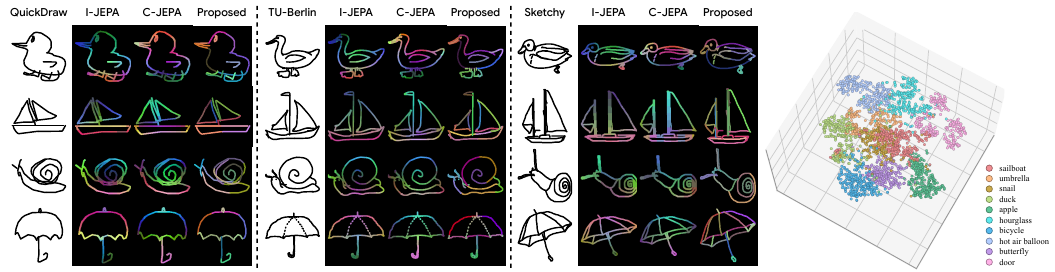}
\caption{\textbf{Feature geometry} (selected examples). Left: PCA of stroke
features of I-JEPA, C-JEPA and \method (Proposed) on four classes in
QuickDraw, TU-Berlin and Sketchy, with one PCA per class fitted on the three
datasets together and its first three components shown as RGB. Raster
features are 16-pixel patches shown on the ink. Right: 3D t-SNE~\cite{vandermaaten2008tsne} of \method's
sketch embeddings for 300 QuickDraw validation sketches of each of ten classes,
the four on the left and six more picked at random.}
\label{fig:pca}
\end{figure*}

\subsection{Implementation Details}
\label{sec:impl}
The stroke and context encoders have 4 and 12 layers of width $D{=}384$ with
6 heads, a 28.4M-parameter encoder for downstream use. The stroke and coarse
predictors have 6 and 4 layers (11.0 to 11.3M and 7.4M). We use AdamW with batch size 256, a cosine learning-rate schedule
peaking at $2.5{\times}10^{-4}$, EMA momentum rising from 0.996 to 1 and bf16
precision (full schedule in Supp.). QuickDraw models train for 400k steps (about 30
epochs) without augmentation. On Sketchy (51k training sketches) we train for
50k steps with batch size 128 and 2.5k warm-up steps, shuffle sketches across
shards and apply a mild affine augmentation to the vector input (Supp.). The
predictors serve pre-training only and are then discarded. Downstream, a sketch is represented by the last
four blocks of the context encoder, each layer-normalised and mean-pooled over
strokes without the start token, and concatenated (1536-D).

\section{Experiments}
\label{sec:experiments}

\noindent\textbf{Data:}
We pre-train on QuickDraw~\cite{jongejan2016quickdraw} (345 classes, 3.45M
class-balanced training sketches)
 and, to study longer drawings, on
Sketchy~\cite{sangkloy2016sketchy} (125 classes, 51k training sketches).
Recognition is evaluated on QuickDraw, TU-Berlin~\cite{eitz2012humans} (250
classes) and Sketchy, all as vector sketches in their original stroke order,
tokenised as in \cref{sec:setup}. No labels are used at any stage of
pre-training.

\noindent\textbf{Protocol and Baselines:}
All encoders are frozen. We pre-train MAE~\cite{he2022mae},
I-JEPA~\cite{assran2023ijepa}, C-JEPA~\cite{mo2024cjepa},
NEPA~\cite{xu2025nepa} and DSeq-JEPA~\cite{he2026dseqjepa} on rendered
QuickDraw sketches for 400k steps
with oﬃcial code, default recipes and ViT-B backbones,
and read out the last four blocks of their encoders
(target encoder if any, as in I-JEPA, 3072-D). A randomly initialised \method encoder gives the floor (the Random Init.\ row of \cref{tab:recognition}). Raster
encoders see QuickDraw sketches drawn with 3-pixel strokes and TU-Berlin and
Sketchy sketches rendered from their original SVG files, at $224{\times}224$.
Stroke-level tasks describe a physical stroke by the
mean feature of its strokes for \method and by patch features pooled under its
ink for raster models, and add a baseline, \emph{Geometry}, the same probe or matcher on
hand-crafted geometric descriptors of each physical stroke.

\begin{table*}[t]
\begin{center}
\caption{\textbf{Sketch recognition.} Top-1 and Top-5 accuracy (\%) of linear probes on frozen features. QuickDraw models are pre-trained for 400k steps.
Sketchy-trained checkpoints are chosen on Sketchy validation and scored on its test split.
Probes have no BatchNorm, except in rows marked $\dagger$, whose plain probe scores below Random Init.\ on QuickDraw (see text), and results with a BatchNorm probe for every row are in the supplementary.
Sketch-specific QuickDraw / TU-Berlin results are from~\cite{bhunia2021vectorization} (test splits), Sketchy from our runs.
\#Param counts the downstream encoder (Stroke-T: our stroke Transformer). Bold and underlined: best and second best within each pre-training block. Shaded: ours. Order: the order in which latent targets are predicted (flat: all at once).}
\small
\renewcommand{\arraystretch}{1.11}
\setlength{\tabcolsep}{2.5pt}
\setlength{\aboverulesep}{2pt}
\setlength{\belowrulesep}{2pt}
\scalebox{1}{
\begin{tabular}{lccccccccccc}
\toprule
\multirow{2}{*}{\textbf{Method}} & \multirow{2}{*}{\textbf{Arch.}} & \multirow{2}{*}{\textbf{\#Param}} & \multicolumn{3}{c}{\textbf{Pre-training Objectives}} & \multicolumn{2}{c}{\textbf{QuickDraw} \cite{jongejan2016quickdraw}} & \multicolumn{2}{c}{\textbf{TU-Berlin} \cite{eitz2012humans}} & \multicolumn{2}{c}{\textbf{Sketchy} \cite{sangkloy2016sketchy}} \\
\cmidrule(lr){4-6}\cmidrule(lr){7-8}\cmidrule(lr){9-10}\cmidrule(lr){11-12}
& & & \textbf{Input} & \textbf{Target} & \textbf{Order} & \textbf{Top-1\(\uparrow\)} & \textbf{Top-5\(\uparrow\)} & \textbf{Top-1\(\uparrow\)} & \textbf{Top-5\(\uparrow\)} & \textbf{Top-1\(\uparrow\)} & \textbf{Top-5\(\uparrow\)} \\
\midrule
Random Init. & Stroke-T & 28M & strokes & -- & -- & 21.00 & 43.50 & 12.89 & 30.09 & 11.87 & 29.37 \\
\hdashline
\multicolumn{12}{l}{\textbf{\emph{Sketch-specific self-supervision}}} \\
Sketch-BERT~\cite{lin2020sketchbert} & Transformer & 7.7M & points & points & -- & 65.60 & 85.30 & 52.90 & 78.10 & 42.97 & 69.81 \\
Sketch2Vec~\cite{bhunia2021vectorization} & Transformer & 44.3M & points & pixels & -- & 67.20 & 86.50 & 55.60 & 79.40 & 24.34 & 47.13 \\%
\hdashline
\multicolumn{12}{l}{\textbf{\emph{Pre-training on QuickDraw \cite{jongejan2016quickdraw}}}} \\
MAE~\cite{he2022mae} & ViT-B/16 & 86M & pixels & pixels & -- & 34.27 & 62.79 & 20.21 & 43.09 & 29.55 & 56.72 \\
I-JEPA~\cite{assran2023ijepa} & ViT-B/16 & 86M & pixels & latent & flat & 50.61 & 77.35 & 25.67 & 50.31 & 27.79 & 53.67 \\
C-JEPA~\cite{mo2024cjepa} & ViT-B/16 & 86M & pixels & latent & flat & \underline{64.75} & 86.95 & 24.92 & 48.58 & 29.05 & 55.55 \\
NEPA~\cite{xu2025nepa}$^\dagger$ & ViT-B/14 & 86M & pixels & latent & raster & 63.39 & \underline{88.02} & \underline{29.06} & \underline{54.46} & \underline{35.71} & \underline{62.12} \\
DSeq-JEPA~\cite{he2026dseqjepa}$^\dagger$ & ViT-B/16 & 86M & pixels & latent & saliency & 35.60 & 63.13 & 20.23 & 43.49 & 20.41 & 44.28 \\
\ours\textbf{\method (fine only)} & \ours\textbf{Stroke-T} & \ours\textbf{28M} & \ours\textbf{strokes} & \ours\textbf{latent} & \ours\textbf{human} & \ours\textbf{68.35} & \ours\textbf{91.39} & \ours\textbf{53.22} & \ours\textbf{79.81} & \ours\textbf{53.12} & \ours\textbf{78.56} \\
\hdashline
\multicolumn{12}{l}{\textbf{\emph{Pre-training on Sketchy \cite{sangkloy2016sketchy}}}} \\
I-JEPA~\cite{assran2023ijepa}$^\dagger$ & ViT-B/16 & 86M & pixels & latent & flat & 27.31 & 54.31 & 25.74 & 51.56 & 37.28 & 65.83 \\
C-JEPA~\cite{mo2024cjepa} & ViT-B/16 & 86M & pixels & latent & flat & 23.92 & 51.24 & \underline{46.23} & \underline{72.41} & \underline{52.85} & \underline{78.20} \\
\ours\textbf{\method (fine only)} & \ours\textbf{Stroke-T} & \ours\textbf{28M} & \ours\textbf{strokes} & \ours\textbf{latent} & \ours\textbf{human} & \ours\underline{57.35} & \ours\underline{83.42} & \ours44.60 & \ours71.50 & \ours51.95 & \ours77.39 \\
\ours\textbf{\method (+ hierarchy)} & \ours\textbf{Stroke-T} & \ours\textbf{28M} & \ours\textbf{strokes} & \ours\textbf{latent} & \ours\textbf{human} & \ours\textbf{58.67} & \ours\textbf{84.56} & \ours\textbf{47.56} & \ours\textbf{74.42} & \ours\textbf{54.15} & \ours\textbf{79.07} \\
\bottomrule
\end{tabular}
}
\label{tab:recognition}
\end{center}
\end{table*}

\noindent\textbf{Sketch Recognition:}
\cref{tab:recognition} reports linear probes on frozen features, a single
linear layer without BatchNorm except in rows marked $\dagger$, whose plain
probe falls below Random Init.\ on QuickDraw (Supp.). There, BatchNorm folds into
the linear layer at test time, so the probe is still linear. NEPA's own
paper also reports a weak linear probe, on ImageNet~\cite{xu2025nepa}. Among the encoders we pre-train on
QuickDraw,
\method leads every column under this probe,
3.60 Top-1 points above C-JEPA in-domain, with 28M parameters against 86M,
and it exceeds the QuickDraw scores of both sketch-specific vector encoders.
The Sketchy block, which tests hierarchical latent dynamics on longer drawings, is
discussed with the ablations in \cref{sec:ablation}.

\noindent\textbf{Feature Geometry:}
Following DINOv2~\cite{oquab2024dinov2}, we fit one PCA per class to stroke
features pooled over three datasets and map the first three components to
RGB (\cref{fig:pca}, left),
reading every model's target encoder at block 10 of 12, centred per sketch (Supp.).
In these selected examples, the colours of \method
change at part boundaries and recur on corresponding parts across drawers and
datasets,
although pre-trained only on QuickDraw and never shown a part label.
Its 1536-D sketch embeddings (\cref{tab:recognition})
also separate selected classes in a 3D t-SNE map (\cref{fig:pca}, right).

\subsection{Downstream Tasks}
\label{sec:downstream}
\begin{figure}[H]
\centering
  \includegraphics[width=\linewidth]{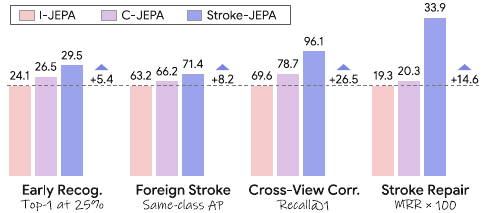}
\caption{\textbf{Downstream tasks} with frozen encoders pre-trained on
QuickDraw (\%): early recognition from 25\% prefixes (raster probes on the
prefix renderer), foreign strokes, cross-view correspondence and stroke repair
(MRR, \cref{sec:downstream}). Bars are scaled to the weaker of I-JEPA and C-JEPA in
each task (dashed line), and triangles give the gain of \method over it in
points.}
\label{fig:downstream}
\end{figure}

A vector sketch records how it was built, and the
five tasks below read that record as one reads a world model: does the encoder
anticipate (early recognition), judge what fits (foreign strokes), keep a
stroke's identity across views and drawers (correspondence), and is its
prediction error informative by itself (stroke repair)? Every learned encoder
is pre-trained on QuickDraw for 400k steps and is kept frozen.
\cref{fig:downstream} gives the overall picture: on four of these tasks \method
leads both raster JEPAs, three times its size, with the widest margins on the
two that use no training, cross-view correspondence and stroke repair.

\noindent\textbf{Foreign-Stroke Detection:}
A physical stroke from another sketch, matched in arc length and lightly
transformed, is inserted after a host stroke. In half of the cases it comes
from a sketch of the same class, where category evidence cannot help. A linear
probe scores every physical stroke. Geometry matches the raster JEPAs on
same-class distractors, whereas \method raises same-class AP from 66.2 to 71.4
and ranks the intruder first in 71.6\% of sketches, against 68.4\% for
Geometry, the strongest baseline (\cref{tab:downstream}, left): it judges
whether a stroke fits its context. Cross-class distractors, which category
evidence alone can give away, are easier for every learned encoder.

\begin{table}[H]
\centering
\caption{\textbf{Stroke-level tasks} on QuickDraw with frozen encoders (\%).
Left: foreign-stroke detection by a linear probe, with AP on same-class and
cross-class distractors and Noise@1, the rate at which the distractor is
ranked first. Right: cross-view correspondence with no training, with Recall@1
(chance 17.4), MRR and Exact, the rate of fully correct
episodes.
Bold: best.}
\label{tab:downstream}
\footnotesize
\setlength{\tabcolsep}{2.6pt}
\renewcommand{\arraystretch}{1.1}
\vspace{-2mm}
\begin{tabular}{lcccccc}
\toprule
& \multicolumn{3}{c}{\textbf{Foreign stroke}} & \multicolumn{3}{c}{\textbf{Correspondence}} \\
\cmidrule(lr){2-4}\cmidrule(lr){5-7}
\textbf{Method} & \textbf{Same AP} & \textbf{Cross AP} & \textbf{Noise@1} & \textbf{R@1} & \textbf{MRR} & \textbf{Exact} \\
\midrule
Geometry & 65.96 & 64.25 & 68.41 & 68.42 & 78.52 & 47.23 \\
\hdashline
I-JEPA~\cite{assran2023ijepa} & 63.20 & 68.90 & 63.46 & 69.57 & 80.78 & 56.52 \\
C-JEPA~\cite{mo2024cjepa} & 66.22 & 71.16 & 65.78 & 78.65 & 87.28 & 73.91 \\
\ours\textbf{\method} & \ours\textbf{71.43} & \ours\textbf{75.39} & \ours\textbf{71.61} & \ours\textbf{96.13} & \ours\textbf{97.93} & \ours\textbf{99.73} \\
\bottomrule
\end{tabular}
\vspace{-3mm}
\end{table}

\noindent\textbf{Cross-View Correspondence:}
Each of 2,760 QuickDraw validation sketches with at least four physical strokes
is matched against two transformed copies of itself (aﬃne, jitter and shuﬄed order, 5,520 episodes) by cosine similarity and Hungarian assignment, with no
training. \method retrieves the correct physical stroke first in 96.1\% of
cases against 78.7\% for C-JEPA, 69.6\% for I-JEPA and 68.4\% for Geometry
(chance 17.4\%), and matches every stroke correctly in 99.7\%
of episodes against 73.9\% (\cref{tab:downstream}, right). Its physical
strokes have tokens of their own, so their identity survives a view change that
moves every pixel.

\noindent\textbf{Early Sketch Recognition:}
A linear head trained on complete QuickDraw sketches is tested on prefixes
with the first 25, 50 and 75\% of physical strokes, the units a drawer adds one
at a time, as in on-the-fly retrieval~\cite{bhunia2020sketchless}. The head never sees a prefix in
training, so the test asks whether the features of a partial sketch already
point to its class. \method
leads on sparse sketches (\cref{fig:downstream}): at 25\% it reaches
29.5\% \mbox{Top-1} against 26.5\% for C-JEPA and 24.1\% for I-JEPA,
and 55.4\% Top-5 against 47.5\% and 45.2\%. A causal encoder trained to predict the next stroke sees each prefix state in distribution, since in pre-training every state is computed from the strokes drawn so far.
A raster encoder instead faces images
sparser than its training data.

\begin{figure}[H]
\centering
\includegraphics[width=\linewidth]{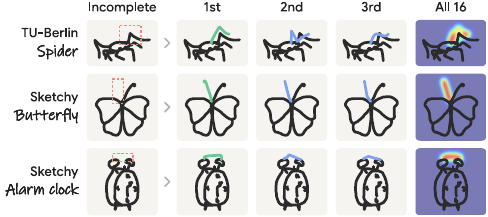}
\caption{\textbf{Stroke repair} by \method's prediction error (selected
examples). Left: one physical stroke removed (red box). Middle: the top three
of 16 same-class candidates sharing its end points. Green: the original stroke,
ranked first by \method and last by I-JEPA and C-JEPA. Blue: other candidates.
Right: saliency of all 16, each weighted by the softmax of \method's negative
standardised prediction error.}
\label{fig:repair}
\end{figure}

\noindent\textbf{Stroke Repair:}
One physical stroke, covering at least 5\% of the ink, is removed from a
QuickDraw, TU-Berlin or Sketchy sketch, and 16 candidates fill the gap: the
original and 15 same-class strokes by QuickDraw users, each moved by a
similarity transform onto the gap's end points. Each model ranks
them by its own prediction error, with no training and its variant chosen on
held-out episodes. \method predicts a candidate's tokens from the strokes
before it, and a raster JEPA predicts the gap's target features from the rest
of the rendered sketch. Over 1,605 episodes \method ranks the original first
(\cref{fig:repair}) in 16.9\% of cases (chance 6.25\%), against 6.1\% for
C-JEPA, 5.5\% for I-JEPA and 12.9\% for a hand-crafted score of overlap with
the host ink, and leads both raster JEPAs on each dataset (McNemar
$p{<}0.004$), with a mean reciprocal rank of 33.9 against 20.3 and 19.3. Its
accuracy rises from 11.9\% for a first stroke to 26.9\% for a last one, as
more of the drawing precedes it, while a randomly initialised encoder stays
near chance (5.0\%). Prediction error, what a world model is trained on, is
thus informative by itself.

\begin{figure}[H]
\centering
\includegraphics[width=\linewidth]{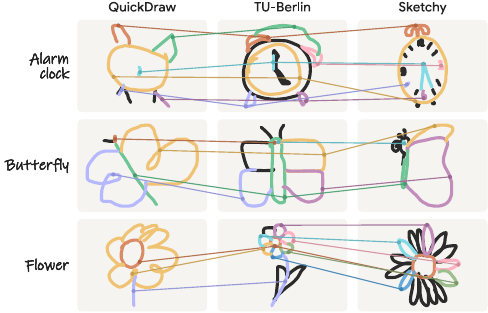}
\caption{\textbf{Cross-dataset stroke correspondence} by \method with no
training (selected examples: alarm clock, butterfly and flower). Lines join
mutual nearest neighbours among the physical strokes of the QuickDraw and
TU-Berlin sketches and of the TU-Berlin and Sketchy sketches of one class (at
most six per pair). Matched strokes share a colour, and black strokes are
unmatched.}
\label{fig:corr}
\end{figure}

\noindent\textbf{Cross-Dataset Correspondence:}
Frozen stroke features also link strokes across datasets. Unlike in cross-view
correspondence, no stroke has an exact counterpart here, only strokes of the
same part in another drawing. On the 11 classes shared by
the part-annotated QuickDraw sketches of SPG~\cite{li2018spg}, TU-Berlin and
Sketchy, an episode pairs two SPG test sketches by different drawers with one
TU-Berlin and one Sketchy sketch of the class. Each physical stroke is matched
to its nearest stroke in another sketch by cosine similarity, with no
training and the readout chosen on validation episodes, and a part label is
carried from each SPG sketch to the other, directly or through the unlabelled
TU-Berlin or Sketchy sketch. Over 1,100 episodes (100 per class) \method
carries the correct label in 71.3\% of cases directly and in 61.3\% and 56.0\%
through TU-Berlin and Sketchy, each with an s.e.\ of 0.7, against 31.3\% for
chance and 37.6\% to 45.2\% for a randomly initialised encoder of the same
architecture, although \method never saw a single part label.
Pre-training alone adds 18 to 26 points. Three selected examples are shown in \cref{fig:corr}.

\subsection{Ablation on Design}
\label{sec:ablation}

\noindent\textbf{Prediction Order:}
Trajectory-decoupled targets let us change the order of prediction alone
(\cref{tab:abl_order}). The human order is best and the reversed order worst,
in Top-1 and in Top-5. Shuffling the order of parts lowers
QuickDraw Top-1 by 1.10 points and shuffling strokes within parts by 0.35, a
random order by 1.01, and drawing backwards, from detail towards the defining
parts, lowers it most (1.29). DSeq-JEPA can compare orders only over the
regions that its saliency map has selected~\cite{he2026dseqjepa}, whereas here
every stroke remains a target under every order, so that nothing but the order
of prediction itself changes.

\begin{table}[H]
\centering
\caption{
\textbf{Prediction order}, order-free target function.
Linear-probe accuracy
(\%) on QuickDraw after 100k steps of pre-training. Bold, underlined: best,
second best. Shaded: default.}
\label{tab:abl_order}
\footnotesize
\setlength{\tabcolsep}{4pt}
\renewcommand{\arraystretch}{1.05}
\vspace{-2mm}
\begin{tabular}{lcc}
\toprule
\textbf{Variant} & \textbf{Top-1} & \textbf{Top-5} \\
\midrule
Reversed & 65.12 & 89.41 \\
Random & 65.40 & 89.57 \\
Strokes shuffled within parts & \underline{66.06} & \underline{89.98} \\
Parts shuffled & 65.31 & 89.58 \\
\ours Human & \ours\textbf{66.41} & \ours\textbf{90.21} \\
\bottomrule
\end{tabular}
\vspace{-3mm}
\end{table}

\noindent\textbf{Hierarchical Latent Dynamics:}
Pre-trained on Sketchy, whose sketches have over three times as many
physical strokes as QuickDraw's, the hierarchy adds 1.32 to 2.96 Top-1 points
over the stroke predictor alone (\cref{tab:recognition}), and \method with the
hierarchy leads C-JEPA, trained with the same exposure of 6.4M sketches, in
every column. I-JEPA collapsed at this budget (training loss
$5{\times}10^{-5}$), so we report its run with twice the exposure, scored with
a BatchNorm probe ($\dagger$) because a plain linear probe reaches only 3.30 QuickDraw
Top-1 on its features. With Sketchy's pen-jump rule, QuickDraw sketches have
only 2.7 parts, so the next part is often the rest of the sketch. \cref{tab:recognition} therefore
reports the stroke predictor alone for QuickDraw pre-training (Supp.), and we
study the hierarchy on Sketchy (\cref{tab:abl_hld}). Each coarse target
improves all three datasets on its own, the next-part target by 1.03, 3.12 and
1.75 and the gist target by 0.29, 2.21 and 0.48, and the two together lead
every column. Without feeding the plan to the stroke predictor, the coarse
losses alone give a mean gain of 2.43 points (2.16 with it), so the benefit
comes from shaping the encoder at part rate rather than from conditioning the
next-stroke prediction. A four-step-ahead stroke target, which lengthens the
horizon alone, lowers the mean by 0.57 points.

\begin{table}[H]
\centering
\caption{\textbf{Hierarchical latent dynamics} with Sketchy pre-training.
Linear-probe Top-1 (\%). Bold, underlined: best, second best per column.
Shaded: default. Only the last row feeds the plan.}
\label{tab:abl_hld}
\footnotesize
\setlength{\tabcolsep}{4pt}
\renewcommand{\arraystretch}{1.05}
\vspace{-2mm}
\begin{tabular}{lccc}
\toprule
\textbf{Variant} & \textbf{QuickDraw} & \textbf{TU-Berlin} & \textbf{Sketchy} \\
\midrule
Fine only (stroke predictor) & 57.35 & 44.60 & 51.95 \\
\quad + 4-step-ahead target & 56.54 & 45.11 & 50.53 \\
\quad + next-part target only & 58.38 & \underline{47.72} & 53.70 \\
\quad + gist target only & 57.64 & 46.81 & 52.43 \\
\quad + both, plan not fed & \underline{58.58} & \textbf{48.31} & \textbf{54.30} \\
\ours\quad + both, plan fed & \ours\textbf{58.67} & \ours 47.56 & \ours\underline{54.15} \\
\bottomrule
\end{tabular}
\vspace{-3mm}
\end{table}

\begin{figure}[H]
\centering
\includegraphics[width=\linewidth]{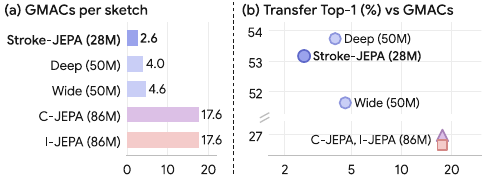}
\caption{\textbf{Efficiency} of 400k-step models. (a) Inference cost per sketch
at $N{=}10$ strokes (an average QuickDraw sketch), in multiply-accumulates with
attention included. (b) Transfer Top-1 (mean of TU-Berlin and Sketchy, probes
of \cref{tab:recognition}) against that cost (log scale), on a broken vertical
axis.}
\label{fig:efficiency}
\end{figure}

\noindent\textbf{Readout and Capacity:}
The causal context encoder is the better feature extractor (\cref{tab:abl_readout}):
reading out the full-attention target encoder instead costs 7.39, 7.86 and
6.10 points. Enlarging the encoder to 50M by width or depth keeps QuickDraw
within 0.25 points at 400k steps, and depth adds 1.79 points on Sketchy. We
keep the 28M encoder, the cheapest at inference (\cref{fig:efficiency}a).

\begin{table}[H]
\centering
\caption{\textbf{Readout and capacity} with QuickDraw pre-training (400k
steps). Linear-probe Top-1 (\%). Bold, underlined: best, second best per
column. Shaded: default.}
\label{tab:abl_readout}
\footnotesize
\setlength{\tabcolsep}{4pt}
\renewcommand{\arraystretch}{1.05}
\vspace{-2mm}
\begin{tabular}{lccc}
\toprule
\textbf{Variant} & \textbf{QuickDraw} & \textbf{TU-Berlin} & \textbf{Sketchy} \\
\midrule
Deeper encoder, 50M & \underline{68.22} & \underline{52.56} & \textbf{54.91} \\
Wider encoder, 50M & 68.10 & 51.29 & 52.00 \\
Target-encoder readout, 28M & 60.96 & 45.36 & 47.02 \\
\ours Context readout, 28M & \ours\textbf{68.35} & \ours\textbf{53.22} & \ours\underline{53.12} \\
\bottomrule
\end{tabular}
\vspace{-3mm}
\end{table}

\noindent\textbf{Efficiency:}
\method is light at inference (\cref{fig:efficiency}). Its cost grows with the
number of strokes rather than with image resolution: a QuickDraw sketch of
average length costs 2.6 GMACs,
6.7× fewer than a standard ViT-B/16 (224×224, 17.6),
 and even the longest sketch we accept ($N{=}64$, 16.6
GMACs) costs less. A raster encoder pays its 17.6 GMACs for every sketch, since a
ViT-B/16 always encodes the 196 patches of the image. At under a sixth of the
compute (a), \method transfers better than both raster JEPAs (b). Its deeper
50M variant transfers 0.6 points better, at 1.5 times the cost of the 28M encoder
(\cref{tab:abl_readout}).

\section{Conclusion}
\label{sec:conclusion}
A sketch is the recorded rollout of a human predictive process, and it
supplies what image-based sequential JEPAs must manufacture: a prediction
order chosen by the person drawing, an action at every step, and a slower
rhythm of parts above the strokes. \method trains a JEPA on this record,
predicting each next stroke in latent space against order-independent targets
while anticipating the next part and the rest of the sketch.
Its order-free targets let the order be ablated alone, and the human order is
prominent among
five. With a third
of the parameters of raster baselines and under a sixth of their compute on an
average sketch, the encoder transfers across sketch
datasets better than raster encoders pre-trained on the same data and leads
them on four stroke-level tasks. We hope sketches become a standard testbed for
sequential and hierarchical latent world models, and we plan to close the loop by
drawing, generating new sketches stroke by stroke with the same stroke predictor.

\section*{Acknowledgements}
We acknowledge the support of UK Research and Innovation (UKRI) through the UKRI AI: Centre for Doctoral Training in AI for Digital Media Inclusion under Grant No.: EP/Y030915/1. For the purpose of open access, the author has applied a Creative Commons Attribution (CC BY) license to any Author Accepted Manuscript version arising.

{
    \small
    \bibliographystyle{ieeenat_fullname}
    \bibliography{main}
}

\newpage
\twocolumn[
\begin{center}
    {\Large Supplementary Material for\\
    \textbf{Stroke-JEPA: Sketching the World One Stroke at a Time}}
\end{center}
]
\setcounter{section}{0}
\renewcommand{\thesection}{\Alph{section}}
\renewcommand{\theHsection}{supp.\Alph{section}}
\renewcommand{\theHfigure}{supp.\arabic{figure}}
\renewcommand{\theHtable}{supp.\arabic{table}}
\renewcommand{\theHequation}{supp.\arabic{equation}}

\setcounter{figure}{0}
\renewcommand{\figurename}{Fig.}
\renewcommand{\thefigure}{S\arabic{figure}}

\setcounter{table}{0}
\renewcommand{\tablename}{Table}
\renewcommand{\thetable}{S\arabic{table}}

\setcounter{equation}{0}
\renewcommand{\theequation}{S\arabic{equation}}

\section{Supplementary Material}
\label{sec:supplement}
\vspace{-1mm}

\noindent This supplementary material complements the main paper, ``Stroke-JEPA: Sketching the World One Stroke at a Time'', with the details it defers here: implementation details and the full pre-training schedules (\cref{sec:supp_impl}), the coarse targets on Sketchy (\cref{sec:sketchy_targets}), the linear-probe protocols with BatchNorm results for every row of Tab.~\mref{1} (\cref{sec:probes}), the hierarchy on QuickDraw (\cref{sec:qd_hier}), the recipe behind the feature-geometry figure (\cref{sec:geometry}), the raster baselines (\cref{sec:raster}), the protocols of the stroke-level tasks (\cref{sec:tasks}) and the inference cost (\cref{sec:cost}).
Tables and equations of this document are numbered S1, S2 and so on,
whereas Tab.~\mref{1}, Fig.~\mref{5} or Sec.~\mref{3.1} refer to the main paper.

\vspace{-2mm}
\section{Implementation Details}
\label{sec:supp_impl}
\vspace{-1mm}

\noindent\textbf{(i) Tokenisation and Data:}
QuickDraw stores each sketch in a 256-pixel frame, and we divide its coordinates by 255. Every physical stroke is cut at turning angles of at least 75$^\circ$, strongest first, skipping any cut that would leave a piece shorter than 32\,px, and pieces longer than 192\,px are split into equal parts (Sec.~\mref{3.1}). Each resulting stroke is resampled by arc length to $L{=}32$ points, expressed relative to its pen-down point $\pen{k}$, so that it keeps its true size instead of being normalised to a unit box. $\Emb$ quantises $\pen{k}$ to a $32{\times}32$ grid and sums learned embeddings of its two quantised coordinates, and the pen-down query $\query{k+1}$ of Eq.~(\mref{3}) has a second table of the same form. A QuickDraw training sketch has 10.00 strokes on average, and a sample of 5,120 validation sketches has 4.96 physical strokes per sketch. Sketches with more than $N{=}64$ strokes are excluded rather than truncated, which keeps 3,448,572 of the 3,450,000 training sketches and 344,852 of the 345,000 validation sketches. Sketchy sketches are read from their SVG files, whose cubic B\'ezier paths we sample into polylines in the order of their recorded timestamps before the same tokeniser. A Sketchy training sketch then has 18.0 physical strokes, 5.3 parts and 19.6 strokes on average, and sketches with more than 128 strokes are excluded rather than truncated (6 of the 51,398 training sketches and 1 of the 6,412 test sketches).

\noindent\textbf{(ii) Architecture:}
The stroke encoder $\fs$ (4 layers) and the context encoder $\fctx$ (12 layers) have width $D{=}384$, 6 attention heads and an MLP ratio of 4, and together form the 28.4M-parameter encoder used downstream. The target encoder $\ftgt$ has the same architecture, with its own copy of $\fs$ and $\Emb$, and its weights are an EMA of the online ones. The stroke predictor $\gfine$ has 6 causal layers (11.0M parameters, or 11.3M when it also reads the plan) and the coarse predictor $\ggist$ has 4 (7.4M). Pre-training thus updates 39.4M parameters for \method (fine only) and 47.1M with the hierarchy. The deeper encoder of Tab.~\mref{5} has 6 stroke-encoder and 22 context-encoder layers at $D{=}384$ (49.7M parameters, with a 10-layer stroke predictor), and the wider one keeps 4 and 12 layers at $D{=}512$ with 8 heads (50.5M). Both are trained with the QuickDraw schedule of \cref{tab:schedule}.

\noindent\textbf{(iii) Pre-Training Schedule:}
\cref{tab:schedule} gives the full schedules. Both use AdamW, a linear warm-up followed by a cosine decay of the learning rate, an EMA momentum rising from 0.996 to 1 over the run, gradient clipping at norm 1 and bf16 precision. The QuickDraw model is trained without augmentation for about 30 passes over the data, which takes 40.4 hours on one H200 GPU, and its final checkpoint is used. Every Sketchy run keeps the checkpoint with the best Sketchy validation accuracy ([iv]).

\begin{table}[H]
\caption{\textbf{Pre-training schedules} of \method. LR: learning rate. Sketches seen: steps times batch size. $\lambda_g$, $\lambda_v$ and $\gamma$: loss weights and variance floor of Sec.~\mref{3.5},
with $\lambda_g{=}0$ for \method (fine only) on both datasets.}
\label{tab:schedule}
\vspace{-2mm}
\tablestyle{4pt}
\begin{tabular}{lcc}
\toprule
\textbf{Setting} & \textbf{QuickDraw} & \textbf{Sketchy} \\
\midrule
Training sketches & 3,448,572 & 51,392 \\
Steps & 400k & 50k \\
Batch size & 256 & 128 \\
Sketches seen & 102.4M & 6.4M \\
Precision & bf16 & bf16 \\
Warm-up steps & 10k & 2.5k \\
LR at start & $10^{-6}$ & $10^{-6}$ \\
Peak LR & $2.5{\times}10^{-4}$ & $2.5{\times}10^{-4}$ \\
LR at end & $10^{-6}$ & $10^{-5}$ \\
AdamW $(\beta_1,\beta_2)$ & (0.9, 0.95) & (0.9, 0.95) \\
Weight decay & 0.05 & 0.05 \\
EMA momentum & $0.996\rightarrow1$ & $0.996\rightarrow1$ \\
Gradient clipping & 1.0 & 1.0 \\
$\lambda_g$ / $\lambda_v$ / $\gamma$ & 0 / 0.1 / 0.5 & 0.5 / 0.1 / 0.5 \\
Augmentation & none & affine ([iv]) \\
Checkpoint & final & best validation \\
\bottomrule
\end{tabular}
\vspace{-2mm}
\end{table}

\noindent\textbf{(iv) Sketchy Pre-Training:}
After the exclusion above, Sketchy is split by reference photograph into 51,392 training, 6,464 validation and 6,411 test sketches of 125 classes, so no photograph appears in two splits. We pre-train on the training split and draw a new permutation of all its sketches at every pass, so that a batch mixes many classes. Each training sketch receives a random affine transform in canvas pixels ($640{\times}480$) about the centre of its bounding box: a rotation of up to $\pm15^\circ$, an isotropic scale of 0.8 to 1.2, a horizontal stretch of 0.9 to 1.1 and a shear of up to $\pm0.1$, then a shift of up to 10\% of the canvas that keeps the sketch on it where possible, and Gaussian point jitter of 1 pixel. The transform moves the pen-down points and the stroke shapes together and keeps every token of the sketch. Every 2.5k steps, a checkpoint is scored by a linear layer on standardised features of the readout of Tab.~\mref{1}, trained on the training split with AdamW for 60 epochs (learning rate $10^{-3}$ or $3{\times}10^{-3}$, weight decay 0 or $10^{-4}$) and evaluated on the validation split, and the run keeps the checkpoint with the best validation Top-1, the earlier one on a tie. This rule keeps step 42.5k for \method (fine only) and 45k with the hierarchy (5.44M and 5.76M sketches seen), and it selects the checkpoints of the middle rows of Tab.~\mref{4} in the same way. All our Sketchy runs start from one shared initialisation (seed 1234), and each middle row of Tab.~\mref{4} changes a single setting of the run it modifies. Tabs.~\mref{1} and~\mref{4}
then probe the kept checkpoint as in \cref{sec:probes}, with Sketchy accuracy on its test split.

\noindent\textbf{(v) Target Invariance Check:}
To measure how far the targets move under a change of order (Sec.~\mref{3.2}), we encode 500 QuickDraw validation sketches in their drawn order and under five random permutations each with the pre-trained target encoder in fp32, undo each permutation on the outputs and compare every target with its unpermuted value. The largest absolute difference over all coordinates is $2.1{\times}10^{-5}$, the size of floating-point rounding. The causal context encoder, by contrast, changes with the order, and this is what Tab.~\mref{3} varies.

\vspace{-2mm}
\section{Coarse Targets on Sketchy}
\label{sec:sketchy_targets}
\vspace{-1mm}

\noindent\textbf{(i) Targets Averaged per Physical Stroke:}
The tokeniser cuts a long physical stroke into several strokes, so a plain mean over strokes, as in Sec.~\mref{3.4}, weights each physical stroke by the number of pieces it was cut into. On Sketchy we therefore first average the targets within each physical stroke. Let $\rho(r)$ be the strokes of physical stroke $r$ and $R_m$ the physical strokes of part $m$. Then
\begin{equation}
\bar{\bm{s}}_r=\frac{1}{|\rho(r)|}\sum_{j\in\rho(r)}\tgt{j},\qquad
\partt{m}=\frac{1}{|R_m|}\sum_{r\in R_m}\bar{\bm{s}}_r,
\label{eq:parent_targets}
\end{equation}
and the gist target $\gist{b_m}$ is the mean of $\bar{\bm{s}}_r$ over the physical strokes that follow boundary $b_m$. A part on Sketchy ends where the pen jumps, so every boundary is the last stroke of a physical stroke and both targets cover whole physical strokes.

\noindent\textbf{(ii) Losses Averaged per Sketch:}
On Sketchy each loss is also averaged within a sketch first and then over the $B$ sketches of a batch,
\begin{equation}
\Lpred=\frac{1}{B}\sum_{i=1}^{B}\frac{1}{N_i}\sum_{k=1}^{N_i}\ell\big(\pred{k}^{(i)},\SG(\tgt{k}^{(i)})\big),
\label{eq:per_sketch}
\end{equation}
where $N_i$ is the number of strokes of sketch $i$. $\Lgist$ is averaged over the boundaries of each sketch in the same way, over the sketches that have at least one boundary, and the variance floor gives the strokes of each sketch a total weight of one when it computes the standard deviation of each dimension over a batch. A sketch of 60 strokes thus weighs as much as one of 10, whereas the batch averages of Eqs.~(\mref{5}) and~(\mref{6}), used on QuickDraw, would give it six times the weight. The QuickDraw pilot of \cref{sec:qd_hier} uses the targets and losses of this section.

\vspace{-2mm}
\section{Linear Probes}
\label{sec:probes}
\vspace{-1mm}

\noindent\textbf{(i) Readout:}
\method represents a sketch by the last four blocks of its causal context encoder, each layer-normalised and mean-pooled over the strokes without the start token, and concatenated (1536-D). A raster model applies its final LayerNorm to the patch tokens of each of its last four blocks, mean-pools them and concatenates the four (3072-D), reading its target encoder if it has one (\cref{sec:raster}). The same features serve both probes below.

\noindent\textbf{(ii) Plain Linear Probe:}
Tab.~\mref{1} trains a single linear layer on the frozen features with SGD (momentum 0.9), and chooses its learning rate, weight decay and number of epochs on held-out training data before training it again on all training data for that many epochs. On QuickDraw, the learning rate (0.01, 0.05 or 0.1) and weight decay (0 or $5{\times}10^{-4}$) are chosen on a class-stratified 5\% development split of the training set, with a cosine decay of the learning rate over at most 8 epochs, and accuracy is reported on the 344,852 validation sketches of \cref{sec:supp_impl}. On TU-Berlin~\cite{eitz2012humans}, the layer is trained for up to 50 epochs with batch size 1024, and the learning rate is divided by 10 at epochs 15, 30 and 45. Its learning rate (0.001, 0.01 or 0.05) and weight decay (0 or $5{\times}10^{-4}$) are chosen on a stratified 10\% development split of the two training folds, the layer is retrained on both folds and tested on the third, and accuracy is averaged over the three folds. Sketchy uses the same layer, grid and schedule, chosen on the validation split, retrained on the training and validation splits and tested on the test split.

\noindent\textbf{(iii) BatchNorm Probe:}
The BatchNorm probe places a BatchNorm layer before the linear layer and trains both with SGD (learning rate 0.01, Nesterov momentum 0.9, weight decay $5{\times}10^{-4}$) for 28 epochs with batch size 256, dividing the learning rate by 10 at epochs 8, 16 and 24, and we report the mean of three seeds. The epoch is chosen on a class-stratified 10\% development split of the training set on QuickDraw, and as for the plain probe on TU-Berlin and Sketchy, where the head is then trained again on all non-test data for that number of epochs. At test time BatchNorm applies fixed statistics, $\mathrm{BN}(\bm{x})=\bm{a}\odot\bm{x}+\bm{b}$, so the probe $W\,\mathrm{BN}(\bm{x})+\bm{c}=W'\bm{x}+\bm{c}'$ with $W'=W\,\mathrm{diag}(\bm{a})$ and $\bm{c}'=W\bm{b}+\bm{c}$ is still a linear classifier on the same features.

\noindent\textbf{(iv) Rows Marked $\dagger$:}
Tab.~\mref{1} uses the BatchNorm probe only in rows whose plain probe scores below the Random Init.\ row on QuickDraw (21.00 Top-1, chance 0.29). Three rows meet this rule (\cref{tab:plain_dagger}): NEPA (2.19), DSeq-JEPA (8.33) and I-JEPA pre-trained on Sketchy (3.30). On the same features, the BatchNorm probe reaches 63.39, 35.60 and 27.31 QuickDraw Top-1 (\cref{tab:bn_all}), so the failure lies in the plain probe rather than in the features.

\begin{table}[H]
\caption{\textbf{Plain linear probe on the rows marked $\dagger$} in Tab.~\mref{1}. Top-1 and Top-5 accuracy (\%) of a single linear layer on the features that Tab.~\mref{1} and \cref{tab:bn_all} probe with BatchNorm. Random Init.\ is the randomly initialised Stroke-T of Tab.~\mref{1}, whose QuickDraw Top-1 sets the threshold. I-JEPA (Sketchy): the run with twice the exposure.}
\label{tab:plain_dagger}
\vspace{-2mm}
\tablestyle{2.6pt}
\begin{tabular}{lcccccc}
\toprule
& \multicolumn{2}{c}{\textbf{QuickDraw}} & \multicolumn{2}{c}{\textbf{TU-Berlin}} & \multicolumn{2}{c}{\textbf{Sketchy}} \\
\cmidrule(lr){2-3}\cmidrule(lr){4-5}\cmidrule(lr){6-7}
\textbf{Method} & \textbf{Top-1$\uparrow$} & \textbf{Top-5$\uparrow$} & \textbf{Top-1$\uparrow$} & \textbf{Top-5$\uparrow$} & \textbf{Top-1$\uparrow$} & \textbf{Top-5$\uparrow$} \\
\midrule
Random Init. & 21.00 & 43.50 & 12.89 & 30.09 & 11.87 & 29.37 \\
\hdashline
NEPA~\cite{xu2025nepa} & 2.19 & 6.30 & 3.80 & 14.54 & 7.50 & 23.41 \\
DSeq-JEPA~\cite{he2026dseqjepa} & 8.33 & 26.47 & 15.18 & 35.02 & 17.01 & 40.25 \\
\makecell[l]{I-JEPA~\cite{assran2023ijepa}\\(Sketchy)} & 3.30 & 14.81 & 18.07 & 41.20 & 26.61 & 54.23 \\
\bottomrule
\end{tabular}
\vspace{-2mm}
\end{table}

\noindent\textbf{(v) BatchNorm Probe on Every Row:}
\cref{tab:bn_all} repeats Tab.~\mref{1} with the BatchNorm probe on every row that we trained, using the same checkpoints. The probe moves \method by less than one point in every column of the QuickDraw block, for instance from 68.35 to 69.22 Top-1 on QuickDraw, and under both probes \method has the best TU-Berlin and Sketchy accuracy of the QuickDraw block.

\begin{table*}[t]
\caption{\textbf{Sketch recognition with a BatchNorm probe on every row.} Top-1 and Top-5 accuracy (\%) of a BatchNorm and linear layer on the frozen features of Tab.~\mref{1}, with the same checkpoints and splits, mean of three seeds. At test time BatchNorm folds into the linear layer. Rows marked $\dagger$ use this probe in Tab.~\mref{1} too, so their values are those of Tab.~\mref{1}.
The sketch-specific rows of Tab.~\mref{1} are not repeated.
I-JEPA in the Sketchy block is the run with twice the exposure, as in Tab.~\mref{1}. Bold and underlined: best and second best within each pre-training block. Shaded: ours.}
\label{tab:bn_all}
\vspace{-2mm}
\tablestyle{4pt}
\begin{tabular}{lcccccccc}
\toprule
& & & \multicolumn{2}{c}{\textbf{QuickDraw}~\cite{jongejan2016quickdraw}} & \multicolumn{2}{c}{\textbf{TU-Berlin}~\cite{eitz2012humans}} & \multicolumn{2}{c}{\textbf{Sketchy}~\cite{sangkloy2016sketchy}} \\
\cmidrule(lr){4-5}\cmidrule(lr){6-7}\cmidrule(lr){8-9}
\textbf{Method} & \textbf{Arch.} & \textbf{\#Param} & \textbf{Top-1$\uparrow$} & \textbf{Top-5$\uparrow$} & \textbf{Top-1$\uparrow$} & \textbf{Top-5$\uparrow$} & \textbf{Top-1$\uparrow$} & \textbf{Top-5$\uparrow$} \\
\midrule
Random Init. & Stroke-T & 28M & 22.49 & 45.57 & 14.19 & 32.15 & 12.66 & 31.39 \\
\hdashline
\multicolumn{9}{l}{\textbf{\emph{Pre-training on QuickDraw~\cite{jongejan2016quickdraw}}}} \\
MAE~\cite{he2022mae} & ViT-B/16 & 86M & 73.78 & 93.81 & 45.36 & 71.81 & 47.34 & 73.99 \\
I-JEPA~\cite{assran2023ijepa} & ViT-B/16 & 86M & \underline{75.81} & \underline{94.70} & 50.10 & 75.53 & 49.88 & 75.35 \\
C-JEPA~\cite{mo2024cjepa} & ViT-B/16 & 86M & \textbf{79.27} & \textbf{95.98} & \underline{52.12} & \underline{76.73} & \underline{52.45} & \underline{77.40} \\
NEPA~\cite{xu2025nepa}$^\dagger$ & ViT-B/14 & 86M & 63.39 & 88.02 & 29.06 & 54.46 & 35.71 & 62.12 \\
DSeq-JEPA~\cite{he2026dseqjepa}$^\dagger$ & ViT-B/16 & 86M & 35.60 & 63.13 & 20.23 & 43.49 & 20.41 & 44.28 \\
\ours\textbf{\method (fine only)} & \ours\textbf{Stroke-T} & \ours\textbf{28M} & \ours69.22 & \ours91.84 & \ours\textbf{52.64} & \ours\textbf{79.35} & \ours\textbf{53.42} & \ours\textbf{78.55} \\
\hdashline
\multicolumn{9}{l}{\textbf{\emph{Pre-training on Sketchy~\cite{sangkloy2016sketchy}}}} \\
I-JEPA~\cite{assran2023ijepa}$^\dagger$ & ViT-B/16 & 86M & 27.31 & 54.31 & 25.74 & 51.56 & 37.28 & 65.83 \\
C-JEPA~\cite{mo2024cjepa} & ViT-B/16 & 86M & 54.88 & 81.71 & \textbf{49.65} & \textbf{75.34} & \textbf{55.95} & \textbf{80.56} \\
\ours\textbf{\method (fine only)} & \ours\textbf{Stroke-T} & \ours\textbf{28M} & \ours\underline{57.12} & \ours\underline{83.27} & \ours44.07 & \ours71.30 & \ours51.46 & \ours77.65 \\
\ours\textbf{\method (+ hierarchy)} & \ours\textbf{Stroke-T} & \ours\textbf{28M} & \ours\textbf{58.18} & \ours\textbf{84.26} & \ours\underline{47.31} & \ours\underline{74.25} & \ours\underline{54.36} & \ours\underline{79.35} \\
\bottomrule
\end{tabular}
\vspace{-3mm}
\end{table*}

\vspace{-2mm}
\section{Hierarchy on QuickDraw}
\label{sec:qd_hier}
\vspace{-1mm}

\noindent Tab.~\mref{1} reports the stroke predictor alone for QuickDraw pre-training. To test the hierarchy on QuickDraw,
we pre-train the three variants of \cref{tab:qd_hier} for 30k steps
from the same initialisation and data order, with batch size 256, 3k warm-up steps and a learning rate rising from $10^{-6}$ to $2.5{\times}10^{-4}$ before a cosine decay to $10^{-5}$. Both use the per-sketch losses of \cref{sec:sketchy_targets}, and the hierarchical model also uses Sketchy's pen-jump parts ($\tau{=}0.25$) and the targets of \cref{eq:parent_targets}. The hierarchy trails the stroke predictor on all three datasets, both at the coarse weight $\lambda_g{=}0.5$ used on Sketchy and at $\lambda_g{=}0.1$ (\cref{tab:qd_hier}).

With the pen-jump rule, a QuickDraw sketch has only 2.7 parts, so the next part is often the rest of the sketch. At 41\% of boundaries the next-part and gist targets are identical, their gradients on the encoder are nearly parallel (cosine 0.99), and both point broadly along the gradient of the stroke loss (cosine 0.5 to 0.8). On QuickDraw, the coarse level therefore repeats what the stroke predictor already learns. On Sketchy, whose sketches are longer and have more parts, it adds to it (Tab.~\mref{4}).

\begin{table}[H]
\caption{\textbf{Hierarchy on QuickDraw pre-training.} Linear-probe Top-1 (\%) after 30k steps from the same initialisation and data order, on QuickDraw (QD), TU-Berlin (TU) and Sketchy (Sk.). $\lambda_g$: weight of the coarse losses. Bold: best. Shaded: the setting of Tab.~\mref{1}.}
\label{tab:qd_hier}
\vspace{-2mm}
\tablestyle{5pt}
\begin{tabular}{lccc}
\toprule
\textbf{Variant} & \textbf{QD$\uparrow$} & \textbf{TU$\uparrow$} & \textbf{Sk.$\uparrow$} \\
\midrule
\ours Stroke predictor only & \ours\textbf{63.44} & \ours\textbf{46.27} & \ours\textbf{48.25} \\
+ hierarchy, $\lambda_g{=}0.5$ & 55.63 & 37.04 & 39.32 \\
+ hierarchy, $\lambda_g{=}0.1$ & 59.79 & 42.71 & 45.71 \\
\bottomrule
\end{tabular}
\vspace{-2mm}
\end{table}

\vspace{-2mm}
\section{Feature Geometry}
\label{sec:geometry}
\vspace{-1mm}

\noindent\textbf{(i) PCA of Stroke Features:}
Following DINOv2~\cite{oquab2024dinov2}, Fig.~\mref{5} (left) colours strokes by the first three principal components of their features. For each class shown, we take QuickDraw validation sketches and TU-Berlin and Sketchy sketches with at most 64 strokes. Every model is read at block 10 of its 12-block full-attention target encoder, per stroke for \method, after layer normalisation, and per 16-pixel patch for I-JEPA and C-JEPA. We subtract each sketch's mean feature, fit one PCA per class and model to the features pooled over the three datasets, and map the first three components to RGB, each scaled to $[0,1]$ over the class. Each stroke of \method takes the colour of its feature, and each patch of a raster model colours the ink inside it. The target encoder sees the whole sketch, as a raster encoder does, and we read block 10 rather than the last block, whose features mostly encode the whole sketch's identity: for \method, the within-sketch share of variance is 13 to 20\% at the last block and 25 to 29\% at block 10.

\noindent\textbf{(ii) t-SNE of Sketch Embeddings:}
Fig.~\mref{5} (right) embeds the first 300 QuickDraw validation sketches of each of ten classes with the 1536-D readout of Tab.~\mref{1}. We standardise the features, reduce them to 50 dimensions by PCA and run 3D t-SNE~\cite{vandermaaten2008tsne} with perplexity 30 and seed 0. The ten classes are the four of the PCA panel (sailboat, umbrella, snail and duck)
and six selected among the 89 classes present in QuickDraw, TU-Berlin and Sketchy: apple, hourglass, bicycle, hot air balloon, butterfly and door.

\vspace{-2mm}
\section{Raster Baselines}
\label{sec:raster}
\vspace{-1mm}

\noindent\textbf{(i) Pre-Training on QuickDraw:}
We train MAE~\cite{he2022mae}, I-JEPA~\cite{assran2023ijepa}, C-JEPA~\cite{mo2024cjepa}, NEPA~\cite{xu2025nepa} and DSeq-JEPA~\cite{he2026dseqjepa} with their official code and ViT-B backbones at $224{\times}224$, for 400k steps at batch size 256, which is 102.4M images, as many sketches as \method sees. Where a published recipe uses a larger batch, we scale its peak learning rate linearly to batch 256 (\cref{tab:raster}). DSeq-JEPA keeps its curriculum, in which the share of saliency-selected regions rises linearly from 0 to 1 over the 400k steps.

\begin{table*}[t]
\caption{\textbf{Raster baselines pre-trained on QuickDraw}, all ViT-B at $224{\times}224$ with batch size 256 for 400k steps. LR: learning rate at the start of warm-up, at its peak and at the end of a cosine decay. RRC: random resized crop with its scale range. Flip: random horizontal flip. Readout: the encoder whose last four blocks give the 3072-D features of Tab.~\mref{1}.}
\label{tab:raster}
\vspace{-2mm}
\tablestyle{5pt}
\begin{tabular}{lllllll}
\toprule
\textbf{Method} & \textbf{Patch} & \textbf{LR start / peak / end} & \textbf{Warm-up} & \textbf{Weight decay} & \textbf{Augmentation} & \textbf{Readout} \\
\midrule
MAE~\cite{he2022mae} & 16 & 0 / $1.5{\times}10^{-4}$ / 0 & 5k & 0.05 & RRC (0.2, 1.0), flip & encoder \\
I-JEPA~\cite{assran2023ijepa} & 16 & $1.25{\times}10^{-5}$ / $1.25{\times}10^{-4}$ / $10^{-6}$ & 10k & $0.04\rightarrow0.4$ & RRC (0.3, 1.0) & target encoder \\
C-JEPA~\cite{mo2024cjepa} & 16 & $1.25{\times}10^{-5}$ / $10^{-4}$ / $10^{-6}$ & 10k & $0.04\rightarrow0.4$ & RRC (0.3, 1.0) & target encoder \\
NEPA~\cite{xu2025nepa} & 14 & 0 / $3{\times}10^{-4}$ / 0 & 10k & 0.05 & RRC (0.08, 1.0), flip & EMA encoder \\
DSeq-JEPA~\cite{he2026dseqjepa} & 16 & $1.25{\times}10^{-5}$ / $1.25{\times}10^{-4}$ / $10^{-6}$ & 10k & $0.04\rightarrow0.4$ & RRC (0.3, 1.0) & target encoder \\
\bottomrule
\end{tabular}
\vspace{-3mm}
\end{table*}

\noindent\textbf{(ii) Rendering and Readout:}
QuickDraw sketches are drawn from their vector strokes at $224{\times}224$ with 3-pixel black lines, centred and scaled with their aspect ratio kept to fit inside a margin of 8\% of the canvas. TU-Berlin and Sketchy sketches are rendered from their original SVG files at $224{\times}224$ with their original stroke width, so the raster models see these datasets as published.
A raster model is read from its target encoder if it has one (its EMA encoder for NEPA) and from its encoder otherwise,
with its final LayerNorm applied to the patch tokens of each of the last four blocks, which are mean-pooled and concatenated (3072-D).

\noindent\textbf{(iii) Pre-Training on Sketchy:}
On Sketchy, I-JEPA and C-JEPA train for 25k steps at batch size 256, the 6.4M sketches that \method sees in 50k steps at batch size 128, with 1,250 warm-up steps. Their learning rate rises from $1.25{\times}10^{-5}$ to $1.25{\times}10^{-4}$ and decays to $10^{-6}$, with weight decay rising from 0.04 to 0.4. Checkpoints saved every 6 epochs and at the last epoch (125 at this exposure) are scored by the BatchNorm probe of \cref{sec:probes}, trained on the training split and evaluated on the validation split (three seeds), and the best is kept, epoch 102 for C-JEPA. I-JEPA collapsed at this exposure, with a training loss of $5{\times}10^{-5}$ and 5.3\% validation accuracy at its best checkpoint, so Tab.~\mref{1} reports I-JEPA trained for 50k steps (12.8M sketches), for which the same rule selects epoch 250.

\vspace{-2mm}
\section{Stroke-Level Tasks}
\label{sec:tasks}
\vspace{-1mm}

\noindent\textbf{(i) Models and Physical-Stroke Features:}
Every task uses the QuickDraw checkpoints of Tab.~\mref{1}, \method, I-JEPA and C-JEPA after 400k steps, and cross-dataset correspondence and repair also use the randomly initialised Stroke-T. The tasks act on physical strokes. For the two tasks of Tab.~\mref{2}, \method describes a physical stroke by the mean feature of its strokes, averaged over the last four context blocks,
and a raster model by its features for an image in which that stroke alone is drawn in its place ($224{\times}224$, 3-pixel lines), averaged over its last four blocks.
The whole sketch gives a global feature $\bm{g}$, the mean of the stroke features for \method and the features of the full image for a raster model, and each stroke feature $\bm{l}$ enters as $[\bm{l},\bm{g},|\bm{l}-\bm{g}|,\bm{l}\odot\bm{g}]$ after $\ell_2$ normalisation.

\noindent\textbf{(ii) Foreign-Stroke Detection:}
Each host is a QuickDraw sketch, 40 per class from the training set for training the probe, 10 for choosing its settings and 20 from the validation set for testing (13,800, 3,450 and 6,900 sketches). A host physical stroke is drawn at random, and the donor stroke comes from another sketch of the same class in half of the hosts and of another class otherwise. It is drawn at random from the donor's three physical strokes closest to the host stroke in arc length, rotated by up to $\pm25^\circ$, scaled to the host stroke's arc length times 0.8 to 1.2, centred on the host stroke with a shift of up to 3.5\% of the frame, and inserted right after it. A linear layer on standardised features scores every physical stroke of the sketch as foreign or not. It is trained with a logistic loss weighted for the rare foreign class and AdamW for 25 epochs, and its learning rate ($10^{-3}$, $3{\times}10^{-3}$ or $10^{-2}$), weight decay (0 or $10^{-4}$) and epoch are chosen by the average precision on the 3,450 selection sketches. The Geometry row describes each physical stroke by 12 values: its log arc length and its length relative to the sketch's median, the width and height of its bounding box, its centroid, the distance between its two ends, the jumps from the previous stroke's end and to the next stroke's start, the distances to the centroids of these two neighbours, and its position in the drawing order. Tab.~\mref{2} reports the average precision on same-class and on cross-class distractors, and Noise@1, the share of test sketches in which the inserted stroke receives the highest score.

\noindent\textbf{(iii) Cross-View Correspondence:}
We take 8 QuickDraw validation sketches per class with at least four physical strokes (2,760 sketches) and make two transformed copies of each (5,520 episodes). A copy is rotated by up to $\pm35^\circ$, scaled by 0.78 to 1.12, stretched by 0.9 to 1.1 along each axis and sheared by up to $\pm0.1$ about the centre of the frame, shifted by up to 5.5\% of the frame, jittered with Gaussian noise of 0.35\% of the frame at every point, and fitted back into the frame if needed.
Physical strokes of the original and the copy are compared by the cosine similarity of the descriptors of [i], with no training. Recall@1 is the share of physical strokes whose counterpart has the highest similarity and MRR the mean reciprocal rank of the counterpart, both averaged over the two directions of an episode. Chance is one over the number of physical strokes, 17.4\% on average. Exact is the share of episodes in which the Hungarian assignment matches every stroke correctly. The Geometry row uses a shape signature that ignores position, rotation and scale: each physical stroke is resampled to 16 points, centred and scaled to unit size, and described by the 120 distances between its points and the 14 cosines of its turning angles.

\noindent\textbf{(iv) Early Sketch Recognition:}
A prefix keeps the first $\lceil fn\rceil$ of a sketch's $n$ physical strokes, at least one, for $f$ of 25, 50 and 75\%. \method uses the linear head of Tab.~\mref{1}, trained on complete QuickDraw training sketches, and pools its causal features over the tokens of the prefix, which equals encoding the prefix alone. A raster model is read from its target encoder on prefixes drawn with 3-pixel lines on a $224{\times}224$ canvas, each stroke at its place in the complete sketch. Its linear head follows the protocol of Tab.~\mref{1} but is trained on complete training sketches drawn by this same renderer, so that training and test images match. Every head is tested on all 344,852 validation sketches.

\noindent\textbf{(v) Cross-Dataset Correspondence:}
The 11 classes present in SPG~\cite{li2018spg}, TU-Berlin and Sketchy each give 30 selection episodes from SPG validation sketches and 100 report episodes from SPG test sketches. An episode pairs two SPG sketches A and C, by different drawers, with one TU-Berlin sketch and one Sketchy sketch of the class, each with at least three physical strokes and at most 64 strokes, and the SPG sketches with at least two part labels. Each half of the TU-Berlin and Sketchy sketches of a class serves only one of the two sets of episodes. Each physical stroke of A is matched to the physical stroke of C with the highest cosine similarity, and the match is correct if the two share a part label. Through TU-Berlin, a stroke of A is matched to its nearest stroke X in the TU-Berlin sketch and X to its nearest stroke in C, and likewise through Sketchy. Every score averages the two directions, A to C and C to A. Chance is the share of the other sketch's physical strokes with the same label, averaged over strokes and directions (31.3\%).
Each encoder chooses its readout on the selection episodes, by the mean of the three scores, among the last four blocks of the context encoder and block 10 of the target encoder, each used as is or centred per sketch.
\method selects the last four context blocks, centred per sketch. The s.e.\ of 0.7 in Sec.~\mref{4.1} is over the 1,100 report episodes.

\noindent\textbf{(vi) Stroke Repair:}
Episodes use the classes present in QuickDraw, TU-Berlin and Sketchy. A host is a QuickDraw validation, TU-Berlin or Sketchy sketch with at least three physical strokes and at most 64 strokes. The removed stroke is drawn at random among the host's physical strokes whose arc length is at least 5\% of the sketch's total and whose chord, the distance between its two ends, is at least 0.2 of its bounding-box diagonal, so that the two ends define a similarity transform. The 15 decoys are physical strokes from 15 other QuickDraw validation sketches of the class. Every candidate, the original included, is rotated, scaled and translated so that its first and last points land on those of the original, with its drawing direction kept, and is then tokenised again. A decoy is kept only if, after this transform, its arc length is 0.67 to 1.5 times that of the original and its bounding-box diagonal 0.5 to 2 times, with the same condition on its chord, so that length and size do not give the original away. The 16 candidates are shuffled in every episode.

\method inserts the candidate at the place of the removed stroke in the drawing order and runs its context encoder, stroke predictor and target encoder on the completed sketch, as in pre-training. The energy of the candidate is the Huber prediction error averaged over the candidate's strokes, or over all strokes of the sketch. A raster JEPA encodes the rendered host without the removed stroke, masks the patches that any candidate touches, or these dilated by one patch, and predicts their features with its own predictor. Its energy is the Huber error of this prediction
against the features that its target encoder gives
for the patches of the completed sketch. For TU-Berlin and Sketchy hosts, the candidate is drawn into the host's own SVG with its stroke width, as in Tab.~\mref{1}. Each model keeps the variant with the best Top-1 on the selection episodes, MRR breaking ties: the candidate's strokes for \method, the dilated patches for C-JEPA and the undilated ones for I-JEPA. The hand-crafted score of Sec.~\mref{4.1}, chosen among three in the same way, is the share of the candidate's length that lies within 3 pixels of the host's ink in a 256-pixel frame, lower being better.

Each class gives up to 2 selection and 6 report episodes per host dataset. This gives 1,605 report episodes (528 QuickDraw, 537 TU-Berlin and 540 Sketchy hosts). Ties are broken at random with a fixed seed. \cref{tab:repair} gives the Top-1 accuracy per host and per position of the removed stroke. \method leads both raster JEPAs on every host, with exact McNemar tests on the paired Top-1 outcomes giving $p{\leq}0.0038$ on each host and $p{<}10^{-21}$ over all hosts.

\begin{table}[H]
\caption{\textbf{Stroke repair} by prediction error, per host dataset and per position of the removed stroke in the drawing order. Top-1 accuracy (\%) over 1,605 report episodes with 16 candidates each (chance 6.25), and MRR ($\times100$) over all of them. QD: QuickDraw, TU: TU-Berlin, Sk.: Sketchy. Bold: best.}
\label{tab:repair}
\vspace{-2mm}
\tablestyle{2.2pt}
\begin{tabular}{lcccccccc}
\toprule
& \multicolumn{3}{c}{\textbf{Host}} & \multicolumn{3}{c}{\textbf{Removed stroke}} & \multicolumn{2}{c}{\textbf{All}} \\
\cmidrule(lr){2-4}\cmidrule(lr){5-7}\cmidrule(lr){8-9}
\textbf{Method} & \textbf{QD} & \textbf{TU} & \textbf{Sk.} & \textbf{First} & \textbf{Mid.} & \textbf{Last} & \textbf{Top-1$\uparrow$} & \textbf{MRR$\uparrow$} \\
\midrule
Random Init. & 4.9 & 6.3 & 3.9 & 4.4 & 5.6 & 2.5 & 5.0 & 20.2 \\
\hdashline
I-JEPA~\cite{assran2023ijepa} & 6.8 & 4.1 & 5.6 & 7.5 & 5.8 & 1.5 & 5.5 & 19.3 \\
C-JEPA~\cite{mo2024cjepa} & 4.7 & 8.2 & 5.4 & 3.1 & 7.0 & 4.0 & 6.1 & 20.3 \\
\ours\textbf{\method} & \ours\textbf{24.8} & \ours\textbf{15.6} & \ours\textbf{10.4} & \ours\textbf{11.9} & \ours\textbf{16.1} & \ours\textbf{26.9} & \ours\textbf{16.9} & \ours\textbf{33.9} \\
\bottomrule
\end{tabular}
\vspace{-2mm}
\end{table}

\vspace{-2mm}
\section{Inference Cost}
\label{sec:cost}
\vspace{-1mm}

\noindent Fig.~\mref{9} counts multiply-accumulates (MACs) of the downstream encoder for one sketch, attention included.
The predictors are not part of the downstream encoder and are not counted; only stroke repair (\cref{sec:tasks}, [vi]) runs them, as an energy function.
A Transformer layer of width $D$ with an MLP ratio of 4 costs $12TD^2+2T^2D$ MACs on $T$ tokens: $4TD^2$ for the attention projections, $8TD^2$ for the MLP and $2T^2D$ for the attention scores and their weighted sum. \method runs its 4-layer stroke encoder on the 32 points and class token of every stroke ($T{=}33$) and its 12-layer context encoder on the $N$ strokes and the start token ($T{=}N{+}1$), all at $D{=}384$. The stroke encoder costs 0.237 GMACs per stroke and the context encoder 0.235 GMACs at $N{=}10$, so the cost of a sketch grows almost linearly with $N$: 0.28, 2.6 and 16.6 GMACs at $N{=}1$, 10 and 64. A ViT-B/16 instead costs 17.6 GMACs for any sketch, from 12 layers at $D{=}768$ on 196 patches and a class token, plus the patch embedding.

\end{document}